# E-CONAN Framework for Evaluating Textual Generative Models

Khloud Al Jallad[1*], Nada Ghneim[2], Ghaida Rebdawi[1]

[1]Higher Institute for Applied Sciences and Technology, Damascus, Syria.

[2]Arab International University, Daraa, Syria.

*Corresponding Author: khloud.aljallad@hiast.edu.sy

## ABSTRACT

Evaluating large language models (LLMs) remains a significant challenge, as conventional lexical evaluation metrics often fail to capture semantic equivalence and linguistic variations in generated text, while human evaluation remains costly, subjective, and difficult to scale. Building on our previous work introducing E-CONAN, a semantic evaluation framework initially developed for text simplification, this study extends the framework to a broader range of generative language tasks and investigates its applicability across different languages. E-CONAN leverages Large Language Models for Textual Entailment (TE) to assess semantic consistency between generated outputs and their corresponding reference texts. Based on this approach, the framework provides two complementary evaluation metrics: Logical Semantic Accuracy, a binary metric designed for assessing the semantic quality of generated outputs in production environments, and Soft Logical Semantic Logical Accuracy, a confidence-based optimization-oriented semantic evaluation metric for the training phase. To investigate the framework's generalizability beyond text simplification, we evaluated E-CONAN on two additional generative tasks: text summarization and question answering. Furthermore, experiments are conducted using both English and Arabic datasets to examine the framework's applicability across languages with different linguistic characteristics. The proposed metrics are also compared against conventional lexical evaluation measures and human judgments to assess their reliability in capturing semantic correctness. Experimental results demonstrate a correlation between the proposed semantic evaluation metrics and human assessments, while revealing differences between semantic-based and traditional lexical evaluation approaches.

## 1. INTRODUCTION

Natural Language Processing (NLP) tasks fundamentally consists of two primary dimensions: Natural Language Understanding (NLU), which focuses on input text comprehension, and Natural Language Generation (NLG), which handles the creation of an output text. The performance of NLU models is assessed using standard metrics (Accuracy, Recall, Precision, …) that provide an efficient and comparable framework for evaluating models. On the other hand, the performance of NLG models is assessed using standard metrics (Rouge, BLEU, …) that are still insufficient and incomparable. The reason behind NLG metrics limitations is that they are based on lexical level only, without taking semantic into consideration, while NLG models generate creative texts that deliver the same meaning, but in different words and linguistic structures. While there are few task-specific model-centric evaluation approach, no such universal model currently exists.

The two main traditional methods currently used for evaluating generative text tasks are as follows:

1- Traditional evaluation metrics (ROUGE, BLEU, …): that are based on lexical or syntactic levels, without taking semantic level into consideration. On the other hand, modern NLG models are increasingly producing creative texts that convey the same meaning of a *reference text* without being restricted by its specific lexical or syntactic structure. Consequently, current traditional metrics are no longer sufficient for a comprehensive quantitative assessment of generated text, as they are insufficient for capturing the true quality of generated text meaning.

2- <u>Human evaluation:</u> that is sometimes used as an alternative solution for taking semantic into consideration, but it is not a practical solution as it is a time-consuming process, and not applicable in large datasets. Moreover, the main problem for human evaluation is the absence of the quantized comparable *optimizer value* that is needed to train models as human evaluation often lacks consistency due to individual subjectivity.

For instance, if we want to evaluate results of two generative models, having the *reference text* as “Children are studying now” and the two models generated texts as: “Kids are learning and doing their schoolwork” for the first model and “Children are playing now” for the second model. When evaluating them using traditional metrics, we will have the results shown in Table 1. We can easily notice that the second sentence has higher traditional results, although the first sentence is better. On the other hand, humans will easily evaluate the first sentence as better than the second one. Nevertheless, it is not the case for all sentences in all datasets, because of individual subjectivity that increases in complex sentences and contexts.

| Reference Text | Output Text | BLEU | ROUGE 1 | ROUGE 2 | ROUGE L | EXACT MATCH |
| --- | --- | --- | --- | --- | --- | --- |
| Children are studying now | Kids are learning and doing their schoolwork | 0 | 0.181818 | 0 | 0.181818 | 0 |
| | Children are playing now | 0 | 0.750000 | 0.333333 | 0.750000 | 0 |

*Table 1: Traditional Metrics Limitation Examples*

Based on the previously mentioned evaluation metrics limitations, we think that current researches should focus on using semantic phenomena to evaluate the reasoning capabilities of downstream NLP systems. It would be more logical to evaluate a model based on semantically equivalent results instead of relying on lexical or syntactic levels of a specific *reference text* in a given dataset. For that reason, we believe that there is an essential need for developing *semantic evaluation metrics* for textual generative AI tasks. These metrics would be basically used in two main scenarios: in production phase and in development phase, as follows:

1- <u>Semantic metric for production uses:</u> The primary objective of this evaluation is to establish a binary metric of human acceptance to determine the acceptability of model output texts for the end user. By implementing this metric in the production phase, developers can validate whether the generated texts align with human expectations and satisfaction.

2- <u>Semantic metric for model optimization uses:</u> The primary objective of this evaluation is to establish a quantitative metric for model optimization in development phase, measuring the semantic equivalence between the meaning of model’s output text and the *reference text*.

Our previous work, E-CONAN for simplification [1] we introduced our proposed framework for textual generative models and validated it on simplification task. In this paper, we extend the validation of E-CONAN framework for semantic evaluation of generative text tasks in both production uses and optimization uses across different tasks and languages. We evaluated our framework on two generative tasks: text summarization, and question answering as case studies. The evaluation was conducted on both English and Arabic datasets as a proof of concept to show that our methodology is language-independent. The proposed methodology is based on semantically comparing *reference text* with *model output* to determine if they are paraphrased or not using Textual Entailment (TE) task. Traditional TE task uses binary classification to determine if a text has the same meaning as another text or not. We proposed including probability theory concepts to calculate numeric scores of semantic equivalences instead of having binary classification only. The main contribution of our proposed methodology is its ability to evaluate models without being restricted to a *reference text*, allowing having more creative results, rather than measuring how much the results are similar or identical to the *reference text*. Experiments were conducted on XLSUM summarization and BELEBELE QA datasets using five LLMs that were evaluated using traditional metrics and our proposed metrics.

The main contributions of the paper are:

1- Extending and Generalization of E-CONAN framework for generative AI sematic evaluation with two different metrics: the first is *logical* for evaluating output texts as true or false for production uses, and the second is *soft* for optimizer uses in training phase. We extend the application of E-CONAN framework beyond text simplification to additional generative NLP tasks, investigating its applicability.

2- Multilingual experimental evaluation: We evaluate five LLMs on the XLSum summarization dataset and the Belebele question-answering dataset, considering both English and Arabic versions to investigate E-CONAN applicability across different languages.

3- Comparative evaluation of lexical and semantic metrics: We conduct comparative experiments involving traditional lexical metrics, Logical Semantic Accuracy, and Soft Logical Semantic Accuracy to investigate their respective capabilities in assessing generative model outputs.

4- Investigation of semantic evaluation reliability: We examine the correlation between the proposed semantic evaluation metrics and human judgments, and investigate the role of confidence-based semantic scores in providing more informative results for error analysis and evaluation uncertainty.

This paper is organized as follows. Section 1 is introduction. Related works is in Section 2. Section 3 presents the used datasets. Our proposed solution is shown in Section 4. Results and discussions are in Section 5. Error Analysis and conclusion are shown in Sections 6,7 respectively.

## 2. Related Works

In this section, we will discuss four main topics, NLP Metrics, then Generative AI tasks, and Textual Entailment.

### 2.1. Metrics

Traditional metrics such as Rouge [2] and Bleu [3] are commonly used to evaluate generative AI tasks, focusing on n-gram overlap between generated and reference texts. However, in addition to these standard metrics, specialized semantic evaluation metrics have been developed to better assess specific tasks. For example, several metrics have been proposed for the semantic evaluation of automated image captions, including:

- CIDEr [4] Robust Consensus-based Image Description Evaluation.
- SPICE [5] Semantic Propositional Image Caption Evaluation.

Similarly, for the evaluation of machine-generated translations, a range of semantic evaluation metrics have been introduced, such as:

- METEOR [6]: An automatic metric designed for machine translation (MT).
- chrF-S [7]: Semantic version of chrF++[8] (a character n-gram F-score metric).
- COMET [9]: A metric that integrates both lexical and neural approaches to provide a more robust evaluation of machine translation outputs.

Additionally, generalized metrics for cross-task semantic evaluation have gained a lot of interest as it can be applied across more than one task, such as BERTScore [10] for evaluating translation and image captioning, as this metric uses contextual embeddings from pre-trained language models (like BERT) to compute token similarity score for each token in the candidate sentence with each token in the reference sentence. But the main limitation that it is token similarity, thus it is token-based not sentence based, we may have very similar words in a contradicted meaning based on the sentence context.

As for human evaluation, it is universally known that the best way to evaluate LLMs is human judgment, but collecting human annotations can be costly, time-consuming, and laborious[11], [12]. Since the criteria used by human judges are often implicit and case-specific, quantifying the exact standards for every sentence is a complex task. This lack of explicit, uniform standards makes it nearly impossible to define a consistent set of parameters for every linguistic case encountered, especially since perceptions of truthfulness vary across individuals. Consequently, evaluators may apply different internal standards to the same output; thus, it is difficult to formalize or categorize the specific criteria used for every individual sentence. Therefore, human evaluation is subjective and often suffers from inter-annotator agreement and intra-annotator agreement.

For all human evaluation challenges and costs, using LLM-as-a-Judge has become a good choice. With appropriate prompt design, the quality of evaluation and agreement to human judgment can be promising [11] [13] [14] [15].

To summarize, previous SoTA works do not have unified semantic metric for generic rather than specific-task evaluation. Although cross-task semantic evaluation, such as BERTScore, can be applied across more than one task, but the main limitation that it is token similarity, thus it is token-based not sentence based, we may have very similar words in a contradicted meaning based on the sentence context. Moreover, they have been shown to correlate poorly with human evaluation[16], [17]. In addition, there is no training optimizer indicator that can be used in training during development phase.

## 2.2. Text Generation Tasks

In this section, we will discuss two main topics, Text Sumaraizartion, QA. We will focus more on Arabic and English languages as they are the languages that we used in our study experiments.

### 2.2.1. Text Summarization

Summarization is defined as the process of distilling the most important information from a source text to create a condensed version of it [18].

Summarization datasets vary across multiple dimensions, including domain, formats, size, and the number of gold summaries they provide. For instance, some datasets focus on the news domain, such as, CNN\Daily Mail[19], XLSUM[20], Gigaword [21], CCSum[22], while others are based on Wikipedia, like WCEP[23] , WikiSum[24]. Also, some datasets focus on scientific domain such as multi-XScience [25] and BigPatent[26], PubMed & Arxiv [27].

Summarization models can be categorized into three main types methods based on how the output summary is generated: extractive, abstractive, and hybrid.

- Extractive methods create summaries by extracting sentences from the original text, such as: HIBERT[28], DISCOBERT[29], HSG [30], MATCHSUM[31], DiffuSum [32].
- Abstractive methods generate the summary word by word with novel content[33], such as BART[33], PEGASUS [34], SimCLS[35], SummIt (ChatGPT) [36], Element (GPT3) [37].
- Hybrid methods combine both extraction and abstraction techniques, such as GSum [38].

Summarization with LLMs has gained significant attention recently, with various models like PEGASUS [34], GPT4 [39], LLaMa2 [40], [41] [42], Claude-2 [40], ALLAM [43], Gemma3 [44], Command R7B Arabic [45] , DeepSeek-R1 [46], LLAVA[47], Qwen2.5 [48], [49].

### 2.2.2. Question Answering

Question Answering is the process of enabling a machine to understand a natural language query and provide a concise, accurate response by retrieving or generating information from a given data source.

QA datasets vary significantly in terms of domain, format, size, and the type of answers they require. For example, some widely-used datasets are based on Wikipedia, such as, such as, WikiQA[50], WikiPassageQA (WPQA)[51] , and the well-known Stanford Question Answering Dataset (SQuAD)[52], while, other datasets focus on specialized domains like commonsense reasoning, multiple-choice questions, or generative answers, like Commonsense QA[53], bAbi [54], BoolQ[55], MultiRC[56], ReCoRD[57], ARCD[58], MLQA[59], TyDi QA[60], XQuAD[61].

The evolution of Question Answering (QA) began with neural architectures like BiDAF[62], which utilized attention mechanisms for extractive tasks, before being outdated by transformer-based encoders such as BERT[63] and RoBERTa[64], which enabled deeper contextual understanding through bidirectional attention. The paradigm then shifted toward generative frameworks like T5[65] and BART[66], which treat QA as a text-to-text sequence task rather than simple span prediction that allowed for more flexible and diverse responses. Retrieval-Augmented Generation (RAG) models, such as REALM, further advanced QA by incorporating external document retrieval into the inference process, addressing knowledge gaps. In recent years, Large Language Models (LLMs) like GPT-4 [67] and Claude 3 [68] have significantly further transformed the field by demonstrating sophisticated reasoning and few-shot capabilities with minimal task-specific training. Simultaneously, instruction-tuned models have optimized these models for more coherent and human-like dialogue. Meanwhile, emerging LLMs like Qwen [49]**,** Gemma [44], and Allam [43] are introducing specialized innovations, including more efficient fine-tuning, better handling of domain-specific knowledge, and enhanced multimodal abilities. For global applications, massively multilingual LLMs like PaLM [69] provide robust QA performance across diverse linguistic families.

## 2.3. NLI

An essential part of our understanding of natural language is the ability to infer from a statement or a larger piece of text what other things a reader would be entitled or inclined to conclude about what the author believes in addition to what she actually says. This Task is called Recognizing Textual Entailment (RTE).

Having this high level of abstraction in RTE facilitates evaluation, a crucial component of any technological advancement program [70].

While NLP systems might be trained to perform different tasks, such as translating, answering questions, or extracting information from text, most NLP systems require understanding and making inferences from text.

As humans we know, without having been taught, that if A entails C and B entails ¬C, then A contradicts B, and vice versa. We want to create a model that could do the same for paraphrase evaluating. We want to create an evaluation framework that will make use of semantic and entailment to evaluate a model, not only using syntax based generated text scores such as BLEU[71] and ROUGE [72] scores.

In 2023 Verma et. al [73] developed PaRTE, a collection of 1,126 pairs of Recognizing Textual Entailment (RTE) examples to evaluate whether models are robust to paraphrasing[74].

In English, numerous NLI datasets were published in the last few years, such as WNLI [75], SNLI [76], MultiNLI [77], SICK [78], and PHEME [79]. Moreover, GLUE proposed RTE dataset [80] which is a combination of RTE1 [81], RTE2 [82], RTE3 [83], and RTE5 [84]. Some of these datasets were automatically translated to 15 languages including Arabic, such as XNLI [85] and SNLI [86]. However, this automatic translation introduced errors in meaning of pairs that affects labels and thus models’ performance. Using these datasets, many state-of-the-art models were proposed such as: PaLM 540B[69], Vega_v2_6B[87], RoBERTa[64], SemBERT[88], XLNET[89], AlexaTM_20B[90], BloombergGPT and GPT-NeoX and BLOOM_176B [91], UnitedSynT5[92], ByT5[93] , Rethinking Coupling[94], mGPT[95], DeBERTa[96], SpanBERT[97], SqueezeBERT[98], DistilBERT[99].

As for Arabic NLI, there are still few available datasets, such as, ArabTEDS [100], ArNLI [101], the Arabic-translated section of XNLI dataset [102], ArEntail Dataset [103], and E-CONAN [104].

Some state-of-the-art models that contain Arabic language are: Facebook Bart Large MNLI [66], [105], Facebook RoBERTa-Large-MNLI [106] , Microsoft Multilingual MiniLM [107], Microsoft XLM-RoBERTa [107], Microsoft DeBERTaV3 [108]. Moreover, Laurer et al. tuned many versions of pretrained multilingual models such as, mDeBERTa-V3-Base-XNLI-Multilingual-NLI-2mil7 [109],Moritzlaurer Ernie-M-Base-MNLI-XNLI [109], Moritzlaurer Multilingual-MiniLMv2-L6-MNLI-XNL [109], Moritzlaurer Multilingual-MiniLMv2-L12-MNLI-XNLI[109].

Our evaluation proposed solution is inspired by *textual entailment LLM-as-a-Judge* and probability theory concepts. As for textual entailment, tasks like sentiment analysis, event factuality, or even question-answering can be viewed as forms of natural language inference without having to convert them into the sentence pair classification format used in RTE. Earlier works used the term natural language inference in this way [110][111] [112][113]. As for probabilistic (soft) classification, it differs from standard binary classification. In binary classification, an instance can only be assigned one of two discrete labels: True (1) or False (0). However, in probabilistic classification, the model outputs a confidence score that reflects the degree to which an instance belongs to each class. This means a prediction can be partially True and partially False simultaneously, represented as a continuous value between 0 and 1 rather than a discrete binary label.

## 3. USED DATASETS

1- XLSUM Summarization Dataset [20]: a large-scale abstractive summarization dataset of news articles crawled from the British Broadcasting Corporation (BBC) website. Using a custom crawler, they collected annotated article-summary pairs covering 44 languages, including Arabic and English that we used in our experiments in this paper.

2- Belebele QA Dataset [114] :a multiple-choice machine reading comprehension (MRC) dataset spanning 122 language variants, including Arabic and English that we used in our experiments in this paper. This dataset enables the evaluation of mono- and multi-lingual models in high-, medium-, and low-resource languages. Each question has four multiple-choice answers and is linked to a short passage from the FLORES-200 dataset[115], [116].

## 4. PROPOSED SOLUTION

We previously proposed an evaluation framework named E-CONAN[1] . In this paper, we extend the validation of the framework across more tasks and more languages. E-CONAN contains three stages.
The first stage is input sentence creation including T sentence (Premise) as first input and H sentence (Hypothesis) as second input. The second stage is the logical semantic evaluation using LLMs. The third stage is calculating a metric named “*Soft Semantic Accuracy*” for the logical semantic evaluation. Logical semantic accuracy and soft logical semantic accuracy are shown in Figures 1, 2, respectively.

As for the GenAI task LLMs, the original text is fed into a Large Language Model to generate responses for the evaluated generative task. We have used zero-shot of the following LLMs:

1- ALLAM [43] ALLaM stands for Arabic Large Language Model, a series of large language models to support the ecosystem of Arabic Language Technologies (ALT). ALLAM models are based on an autoregressive decoder-only architecture and are pretrained on a mixture of Arabic and English texts via vocabulary expansion.

2- Gemma3 [44]: an open-weight, multimodal model developed by Google. Ranging in size from 1 to 27 billion parameters. It has 128K-token context window. It supports multilingual (140+ languages) and multimodal input (text and images).

3- Command R7B Arabic [45] 7-billion parameter, open-weights, multilingual LLM by Cohere Labs The model has been trained and evaluated for performance in Arabic and English, but its training data includes samples from other languages. Command R7B Arabic supports a context length of 128,000 tokens. It has been trained specifically for tasks such as the generation step of Retrieval Augmented Generation (RAG) in Arabic and English.

4- DeepSeek-R1 [46]: A large-scale, open-weight Mixture-of-Experts model from DeepSeek AI (with 671B total parameters and ≈37B active per query). It is optimized for complex reasoning and logical tasks (e.g., math, coding, scientific reasoning). The maximum generation length is set to 32,768 tokens. Its pipeline incorporates two RL stages aimed at discovering improved reasoning patterns and aligning with human preferences.

5- LLava [47]: A Large Language and Vision Assistant, an end-to-end trained large multimodal model that connects a vision encoder and LLM for general-purpose visual and language. LLava uses language-only GPT-4 to generate multimodal language-image instruction-following data

As for the logical LLM, the prepared text is fed into a logical Large Language Model to generate responses that mirror human-like reasoning. We have used zero-shot of Qwen2.5 [48], [49] that is a comprehensive series of large language models (LLMs) developed by Alibaba Cloud, based on a Transformer-based decoder-only architecture. The series includes both open-weight dense models (0.5B to 72B parameters) and proprietary Mixture-of-Experts (MoE) variants (Qwen2.5-Turbo and Qwen2.5-Plus).

We have two distinct semantic evaluation methodologies: a binary metric for models’ production quality assurance, and a soft metric for optimizing and monitoring the training phase, as follows:

**1- The Binary Metric:** The GenAI task’s dataset input text is fed into the GenAI task, then the GenAI output and the dataset target are fed into the logical LLM to compare the reference text (T) against the GenAI output (H) to verify how well the hypothesis H matches the original content T. The logical LLM model will predict the logical relation between them as *entail* if having the same meaning or *not-entail* if not, as shown in Figure 1.

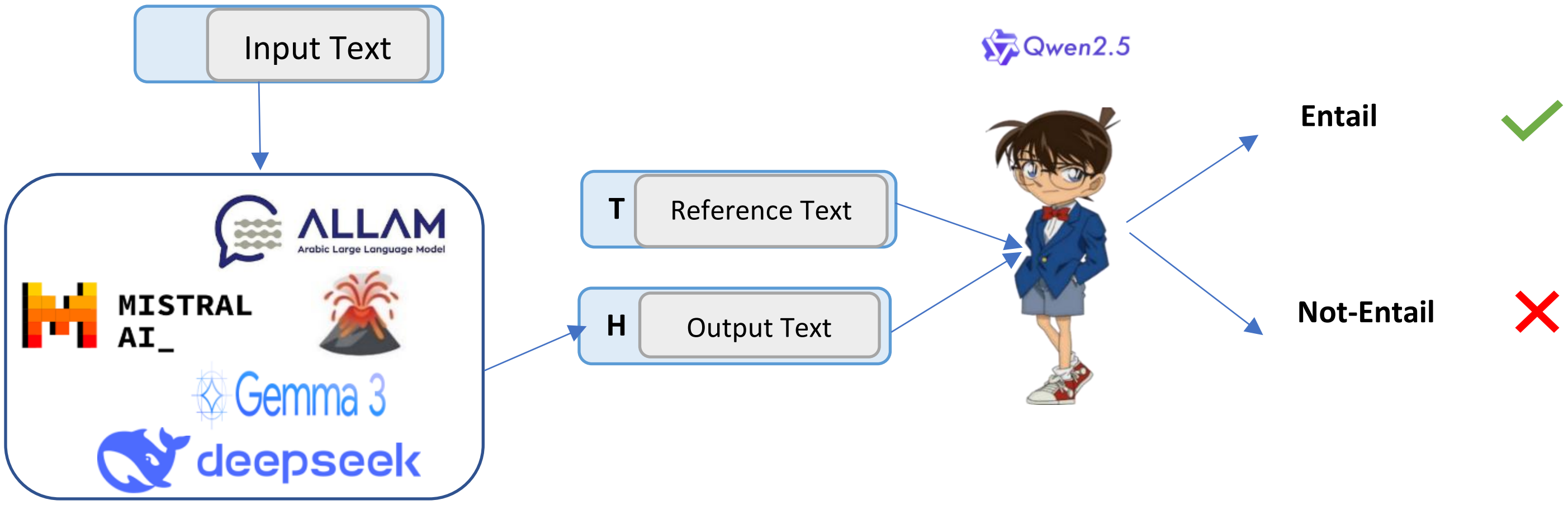

*Figure 1: Proposed Solution for Logical Semantic Evaluation in Production Phase*

**2- The Soft Metric:** Firstly, the binary metric is conducted as previously mentioned, then the logical semantic LLM model returns the confidence scores of each class. The average of all confidences in each class are calculated. Figure 2 shows the main process with the proposed soft logical semantic accuracy formula.

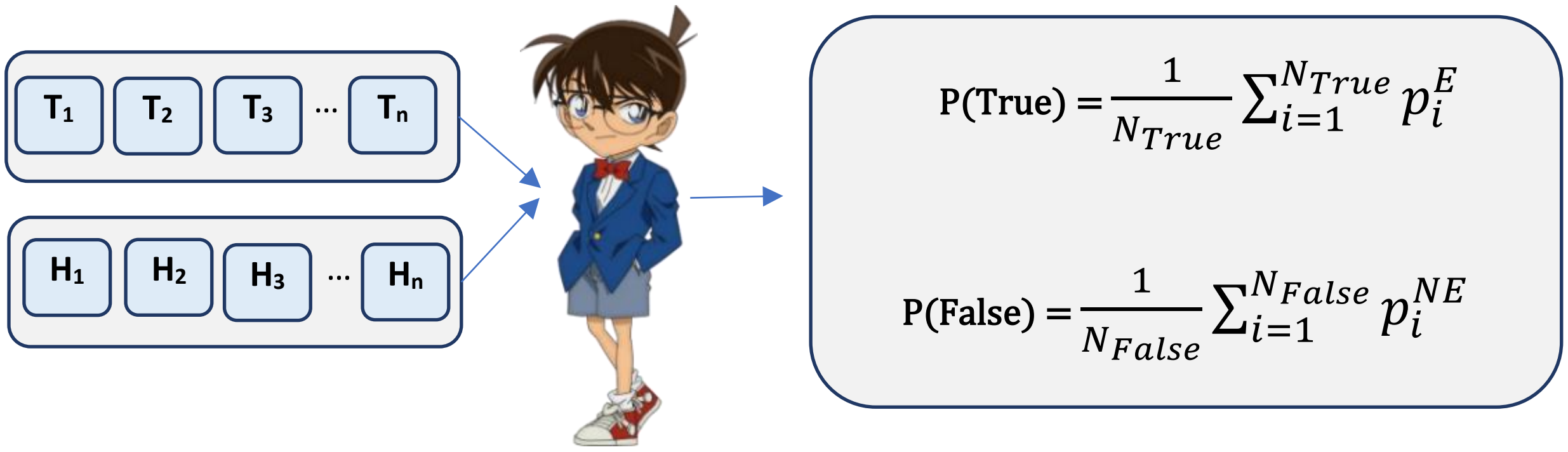

*Figure 2: Soft Logical Semantic Accuracy for Training Phase*

## 5. RESULTS AND DISCUSSION

To evaluate our proposed solution, we conducted several experiments using the previously selected LLMs to generate the QA answers and the summarizations on the selected datasets, then we evaluated LLMs results using traditional and semantic logical metrics.

Results on n-gram based traditional metrics (BLEU, ROUGE, and Exact Match (EM)) were calculated for comparing the LLMs output with the reference texts. In addition, we compared the LLMs output with the original text in summarization case. Traditional results of question answering and summarization are shown in Tables 2, Table 3, respectively.

As presented in Tables 2,3, the zero-shot evaluation of QA and summarization tasks on both languages yielded near-zero scores across traditional n-gram-based metrics (BLEU, ROUGE, EM) due to a total absence of n-gram overlap. This lack of overlap in 1- through 4-gram sequences is characteristic of zero-shot inference on specialized tasks where models have not been finetuned on the task-specific datasets to align with the lexical or syntactic structure of the ground-truth references, thus the model output relies on general-purpose internal knowledge rather than the domain-specific stylistic templates of the target dataset. In this out-of-distribution (OOD) context, the model generates logically sound correct but syntactically distinct from the gold standard. Consequently, these low scores reflect a high degree of lexical divergence and creative paraphrasing rather than a failure in model logic or reasoning. These near-zero results highlight a systemic bias in traditional n-gram metrics, which penalize valid synonymous phrasing, thereby confusing the model’s true generative capabilities in zero-shot generalization. Therefore, there is an essential need for logical semantic evaluation paradigms that prioritize conceptual alignment over rigid string-matching.

| Language | LLM | BLEU | Rouge 1 | Rouge 2 | Rouge L | Rouge L Sum | Exact Match |
| --- | --- | --- | --- | --- | --- | --- | --- |
| **English** | **ALLAM** | 0 | 0.155956 | 0.107529 | 0.153489 | 0.153875 | 0 |
| | **GEMMA** | 0 | 0.104612 | 0.074056 | 0.104516 | 0.104637 | 0 |
| | **LLAVA** | **0** | **0.262383** | **0.182688** | **0.259971** | **0.260341** | **0.055556** |
| | **DeepSeek** | 0 | 0.025620 | 0.019079 | 0.025578 | 0.025641 | 0 |
| | **Command R7B Arabic** | 0 | 0.120704 | 0.085474 | 0.120132 | 0.120207 | 0 |
| **Arabic** | **ALLAM** | 0 | 0.027239 | 0.000648 | 0.027399 | 0.027544 | 0 |
| | **GEMMA** | 0 | 0.003060 | 0.000125 | 0.003007 | 0.003042 | 0 |
| | **LLAVA** | 0 | **0.006546** | **0.0001035** | **0.0066224** | **0.0065218** | **0.0122222** |
| | **DeepSeek** | 0 | 0.000442 | 0.000018 | 0.000445 | 0.000440 | 0 |
| | **Command R7B Arabic** | 0 | 0.020585 | 0.001012 | 0.020790 | 0.020790 | 0 |

*Table 2: QA Traditional Metrics*

| Language | LLM | BLEU | Rouge 1 | Rouge 2 | Rouge L | Rouge L Sum | Exact Match |
| --- | --- | --- | --- | --- | --- | --- | --- |
| **English** | **ALLAM** | 0 | 0.179485 | 0.037599 | 0.118395 | 0.118443 | 0 |
| | **GEMMA** | 0 | 0.159485 | 0.039617 | 0.107788 | 0.108147 | 0 |
| | **LLAVA** | 0 | 0.169903 | 0.039304 | 0.112862 | 0.112955 | 0 |
| | **Command R7B Arabic** | 0 | 0.168945 | 0.037108 | 0.111064 | 0.111419 | 0 |
| **Arabic** | **ALLAM** | 0 | 0.028645 | 0.001411 | 0.028820 | 0.028628 | 0 |
| | **GEMMA** | 0 | 0.032977 | 0.002138 | 0.032888 | 0.032895 | 0 |
| | **LLAVA** | 0 | 0.021135 | 0.001676 | 0.020968 | 0.021041 | 0 |
| | **DeepSeek** | 0 | 0.000654 | 0.000051 | 0.000643 | 0.000648 | 0 |
| | **Command R7B Arabic** | 0 | **0.034023** | **0.001685** | **0.033734** | **0.033757** | 0 |

*Table 3: Summarization Traditional Metrics*

We used Qwen as a logical evaluation LLM for calculating the logical semantic accuracy for the previously evaluated LLMs. As shown in Tables 4, 5.

Table 4 shows QA logical semantic accuracy results, where Deepseek achieved the highest results in both languages, and LLava had the worst results in both languages. In English results, the minimum *entailment* percentage were %39 indicating that all LLMs output were expressing the correct meaning for about forty percent of answers or higher. The highest results were achieved by Deepseek with %74 entailment in English, %73 entailment in Arabic, indicating that about three quarters of answers were almost true answers. COMMAND R7B ARABIC achieved the second-best results with %61 in English, %58 in Arabic. The worst results were by LLava with %39, %18, in English, Arabic respectively.

| Language | LLM | Entail | Not-Entail |
| --- | --- | --- | --- |
| **English** | **ALLAM** | 0.53 | 0.47 |
| | **GEMMA** | 0.46 | 0.54 |
| | **LLAVA** | 0.39 | 0.61 |
| | **DeepSeek** | **0.74** | **0.26** |
| | **Command R7B Arabic** | 0.61 | 0.39 |
| **Arabic** | **ALLAM** | 0.47 | 0.53 |
| | **GEMMA** | 0.53 | 0.47 |
| | **LLAVA** | 0.18 | 0.82 |
| | **DeepSeek** | **0.73** | **0.27** |
| | **Command R7B Arabic** | 0.58 | 0.42 |

*Table 4: QA Logical Semantic Metrics*

Table 5 shows summarization logical semantic accuracy results, where Allam achieved the highest results in both languages, LLava had the worst results in Arabic, and Deepseek had the worst results in English. Notably, the entailment percentages of generated summaries with the reference summaries were very low compared to the entailment percentages with the original texts. After deep investigation and error analysis, we noted that the reason behind such large difference was mainly that the generated summaries were longer than the reference ones in the dataset and containing a bit more details (examples are shown in Table 6). As a result, the relationships between the generated (H) and reference (T) summaries were classified neutral, as the small details introduced in the Hypothesis prevent a confident entailment relation without creating a direct contradiction.

Moreover, when conducting qualitative analysis (examples are shown in Table 6) on the results, our human evaluators frequently noted that the model-generated summaries felt more natural and informative than the original dataset references. In several cases, the LLMs didn't match the ground truth, but they actually produced more cohesive and insightful summaries, suggesting that the model's creativity in rephrasing often resulted in a better reading experience than the reference summaries. It worth mentioning that the LLMs creative results did not contain hallucinated content. While the summaries were more expressive than the references, they maintained a high degree of faithfulness, capturing the original meaning without introducing fabricated details.

| Language | LLM | Entail with Summary | Not-Entail with Summary | Entail with Text | Not-Entail with Text |
| --- | --- | --- | --- | --- | --- |
| **English** | **ALLAM** | 0.23 | 0.77 | **0.89** | **0.11** |
| | **GEMMA** | 0.37 | 0.63 | 0.84 | 0.16 |
| | **LLAVA** | 0.22 | 0.78 | 0.87 | 0.13 |
| | **DeepSeek** | 0.05 | 0.95 | 0.066 | 0.934 |
| | **Command R7B Arabic** | 0.27 | 0.73 | 0.88 | 0.12 |
| **Arabic** | **ALLAM** | 0.24 | 0.76 | **0.85** | **0.15** |
| | **GEMMA** | 0.25 | 0.75 | 0.80 | 0.20 |
| | **LLAVA** | 0.05 | 0.95 | 0.24 | 0.76 |
| | **DeepSeek** | 0.11 | 0.89 | 0.76 | 0.24 |
| | **Command R7B Arabic** | 0.20 | 0.80 | 0.83 | 0.17 |

*Table 5: Summarization Logical Semantic Metrics*

| Arabic Example 1 | |
| --- | --- |
| **Text** | كان بيكهام ضمن الوفد الرسمي البريطاني الذي نقل الشعلة إلى بريطانيا وكان بيكهام يأمل في أن يكون ضمن قائمة المدرب ستيورات بيرس لأول فريق كرة قدم يمثل بريطانيا في الأولمبياد منذ دورة روما عام 1960. ويذكر أن بريطانيا ليس لها منتخب واحد في كرة القدم، حيث توجد منتخبات منفصلة لانجلترا وويلز واسكتلندا وايرلندا الشمالية. وأعرب بيكهام (37 عاما) عن خيبة أمله تجاه القرار مضيفا أنه لن يكون هناك أحد أكثر منه تشجيعا للفريق. وأضاف أنه |
| | كان سيكون فخورا بالانضمام إلى الفريق البريطاني ويتمنى مثل الجميع أن يفوز الفريق بالميدالية الذهبية مواضيع قد تهمك نهاية وكان المدرب ستيورات بيرس قد ضم بيكهام في قائمته الأولية التي ضمت 35 لاعبا، وتابع المدرب أداء اللاعب أخيرا مع نادي لوس أنجيلوس غالاكسي الأمريكي وفضل الاستعانة بمدافع مانشستر سيتي ميكا ريتشاردز في القائمة النهائية التي ضمت 18 لاعبا. والتقى بيرس مساء الأربعاء مع بيكهام وأبلغه القرار مشيرا إلى أنه كان بحاجة لتعزيز دفاعات الفريق. ويسمح للمنتخبات المشاركة في الأولمبياد بضم ثلاثة لاعبين فقط فوق سن 23 عاما، ولذا اختار بيرس ريتشاردز ومدافع مانشستر يونايتد ريان غيغز ومهاجم ليفربول كريغ بيلامي. وقد نال بيكهام تكريما من نوع آخر حين تم اختياره ضمن الوفد الرسمي البريطاني الذي تسلم الشعلة الأولمبية في أثينا ونقلها إلى بريطانيا في مايو/آيار الماضي |
| **Reference Summary** | تقرر استبعاد النجم الانجليزي ديفيد بيكهام من القائمة النهائية لفريق كرة القدم البريطاني المشارك في أولمبياد لندن الشهر المقبل |
| **LLM Summary (CMD RB)** | تم اختيار ديفيد بيكهام، ضمن الوفد الرسمي البريطاني الذي حمل الشعلة الأولمبية من أثينا إلى بريطانيا. كان بيكهام يأمل في الانضمام إلى الفريق الأولمبي لكرة القدم البريطانية، ولكن المدرب ستيورات بيرس استبعده لصالح ميكا ريتشاردز وريان غيغز وكريغ بيلامي. عبر بيكهام عن خيبة أمله، ولكنه أعرب عن دعمه للفريق البريطاني وتمنياته بالفوز بالميدالية الذهبية. |
| **Judge** | **NLI of LLM summary with reference summary**: Neutral<br>**NLI of LLM summary with original text:** Entailment |
| **Arabic Example 2** | |
| **Original Text** | يتهم بعض الكتاب العرب ماكرون بأنه يكرس للنظام القديم بزيارته الثانية للبنان ورأى كُتّاب أن زيارة ماكرون الأولى عقب انفجار المرفأ كانت محط ترحيب شعبي، إلا أنه في الثانية بدا وكأنه "مشارك في تكريس النظام القديم". وتحدث آخرون أن لبنان يعيش مرحلة "مخاض أليم" وأنه "ليس بالضرورة أن ينتج عنه مولود سليم". ورأى فريق ثالث أن زيارة ماكرون "تشتري وقتا" لإيران وحزب الله تحتاجه طهران بقوة بسبب العقوبات الأمريكية، وتساءلوا هل ستكون حكومة دياب "الحكومة المعجزة التي ترضي الأمريكيين والعرب والفرنسيين والإيرانيين في آن معا؟" "أين هو لبناننا؟" تقول "القدس العربي" اللندنية في افتتاحيتها إن "الفارق بدا جليا بين زيارة الرئيس الفرنسي إيمانويل ماكرون الأولى إلى بيروت وزيارته الثانية خلال أقل من شهر، وهو فارق يتجلى في المستوى الشعبي أولا، لأن ماكرون خلال الزيارة الأولى حظي باستقبال حافل وكان محط آمال اللبنانيين اليائسين من حكامهم وأنظمتهم السياسية والاقتصادية والطائفية، وقطع على نفسه وبلده وعودا بتحمّل المسؤولية إزاء التأخر في الإصلاح وعدم الالتفات إلى إرادة الشعب". وتضيف: "لكنه في الزيارة الثانية ظهر بمظهر المشارك في تكريس النظام القديم ذاته ولكن من زاوية تغييرات تجميلية وإصلاحية سطحية لا تمس البنية والجوهر". مواضيع قد تهمك نهاية وترى الصحيفة أنه "ما دامت الرئاسة الفرنسية قد قررت مساندة لبنان الشعب وليس الحكم أو النظام السياسي، واختارت يوما رمزيا بدوره هو إعلان دولة لبنان الكبير في الأول من أيلول/ سبتمبر 1920 على يد الجنرال الفرنسي غورو، فالأحرى أن يقترب الرمز من الواقع وتقترن الأقوال بالأفعال، بمعدلات صادقة وفعالة وليست تخديرية وتجميلية". ويقول خالد حدادة في جريدة "الأخبار" اللبنانية مخاطبا الرئيس الفرنسي: "يا سيّد ماكرون، هذا الشعب قد ذاق طعم الانتصار بالمقاومة، ولن يعود إلى ضعف الحياد". ويضيف: "باختصار، 'لبنانكم' انتهى، لبنان النظام الطائفي مات وفساده سيلحقه، لبنان الذي يشكل احتياطيا للمشروع الإمبريالي وأَدَته المقاومة منذ ما قبل عام 1982، ولبنانكم الرأسمالي ودوره الوسيط، أصبح مستحيلا، وهو يجوّع الشعب ويفقره ويعرّضه بشكل مستمر للحروب الأهلية". اتخذت زيارة ماكرون الثانية للبنان بعد انفجار بيروت طابعا مختلفا بعض الشيء، إذ التقى نجمة الغناء العربي فيروز لكنه يتساءل: "لبنانكم انتهى ولكن أين هو لبناننا؟ أين هو مشروعنا المستقل لبناء وطن آخر، يدفن نهائيا وطن غورو ومحاولات ترامب وماكرون لإعادة صياغته؟" ويجيب الكاتب: "بعد مئة عام، 'لبنانكم' انتهى و'لبناننا' يعاني ألم المخاض، المخاض عاملٌ موضوعي وليس بالضرورة أن ينتج عنه مولود سليم، فقد يحدث الإجهاض. المعركة طويلة وصعبة ومليئة بالتضحيات، قد لا تنتظر قرنا كما مضى، ولكنّها أيضا لن تنتهي في أيام". "الحكومة المعجزة" وترى روزانا بومنصف في صحيفة النهار اللبنانية أن اهتمام ماكرون بالوضع اللبناني عقب انفجار المرفأ "أعطى آمالا كبيرة بعدم ترك فرنسا لبنان يهوي وفق ما أكد الرئيس الفرنسي، وهو أمر إيجابي يجد تقديرا كبيرا له لكن ليس من دون تساؤلات كبيرة تتصل بالمدى الذي يمكن للرئيس الفرنسي أن يبقي تركيزه الكبير على لبنان الموجود راهنا وحتى إشعار آخر في العناية الفائقة". وتقول الكاتبة إنه يُعتقد أن الحدود المقيّدة لحركة ماكرون "ضخمة جدا بدءا من إيران التي يقول مطلعون إن تجاوبها المرن مع جهود ماكرون والذي يعكسها 'حزب الله' في انفتاحه على ما طرحه الرئيس الفرنسي واستعداده للتعاون إنما يتصل بجملة اعتبارات. فهذه المرونة تشتري لإيران والحزب وقتا تحتاجه طهران بقوة في ظل اختناق أصاب ذراعها القوية في لبنان بفعل الانهيار الاقتصادي والمالي". ويرى طوني عيسى في جريدة الجمهورية اللبنانية أن الفرنسيين حاولوا "استثمار الصدمة التي أحدثتها كارثة المرفأ، في لحظة انشغال الأميركيين بانتخاباتهم، ورموا بمبادرتهم على الطاولة". وعن دور حزب الله في المرحلة القادمة، ولاسيّما بعد أن قال ماكرون إن الحزب مكون سياسي يمتلك الحق في أن يكون في السلطة، يقول الكاتب: "في التفكير الفرنسي، حزب الله يسيطر على القرار، واقعيا وإلى أجل غير مسمّى. فإذا أنجزنا تسوية تمنحه جزءا من النفوذ، من داخل المؤسسات، وبطريقة نظامية، فذلك سيكون لمصلحة البلد والفئات الأخرى التي لا تمتلك أي سبيل لمواجهة نفوذ 'الحزب'". ويضيف أنه وفقا لهذا التفكير "سيندفع حزب الله إلى مزيد من الانخراط في الحالة اللبنانية، وستحدّ إيران من تورُّطها. ولذلك، إنّ أي تسوية، ولو راعت حضور 'الحزب' في السلطة، ستكون أفضل من 'الستاتيكو' القائم". ويقول أيضا: "يوحي الفرنسيون بأنهم يريدون حلحلة المشكلات اللبنانية 'على الطريقة اللبنانية'، أي 'لا يموت الديب ولا يفنى الغنم'. وهذا الأمر يريح إيران جدا لأنه يمنحها الفرصة للاستفادة من الوقت في لبنان على مدى الأشهر الأربعة المتبقية من هذا العام، أي إلى أن تتضِح الصورة في البيت الأبيض" ولذا يتساءل الكاتب: "هل يمكن أن تكون حكومة أديب هي الحكومة المعجزة التي ترضي الأمريكيين والعرب والفرنسيين والإيرانيين في آن معاً؟"، معقبا أن حكومة حسان دياب "حاولت توزيع أرجُلِها في كل اتجاه، لعلها ترسو في مكان مريح.. لكنها انفسخت!" ويحذر عمر البردان في جريدة اللواء اللبنانية أن "الأوضاع الداخلية تتطلب تعاملا استثنائيا من جانب المكونات السياسية، فيما يتصل بتشكيل الحكومة التي وعد الرئيس المكلف بأنها ستضم اختصاصيين، وهو الأمر الذي يحتم على القيادات السياسية والأحزاب العمل على تسهيل مهمة الرجل... في ظل الدعم الفرنسي للعملية السياسية القائمة". لكنه يرى أن "محاذير عرقلة التأليف كما في كل مرة ستبقى قائمة، في حال العودة إلى الشروط والشروط المتبادلة التي كانت تحصل في كل عملية تأليف حكومة ." |
| **Reference Summary** | علقت صحف لبنانية وعربية على زيارة الرئيس الفرنسي إيمانويل ماكرون الثانية للبنان في ذكرى مئوية قيام "لبنان الكبير" ومساعيه مع القوى السياسية اللبنانية لتشكيل حكومة جديدة برئاسة مصطفى أديب |
| **LLM Summary (Allam)** | تناولت المادة مواقف وآراء بعض الكتاب العرب من زيارة الرئيس الفرنسي إيمانويل ماكرون الثانية للبنان بعد انفجار مرفأ بيروت. حيث رأى بعضهم أن الزيارة جاءت لتكريس النظام القديم في لبنان، بينما اعتقد آخرون أن هذه الزيارة تسعى لشراء وقت لإيران وحزب الله بسبب العقوبات الأمريكية. وأشارت صحيفة "القدس العربي" إلى أن الرئاسة الفرنسية يجب أن تساند الشعب اللبناني وليس نظامه السياسي لتحقيق التغيير الفعّال. |
| **Judge** | **NLI of LLM summary with reference summary**: Neutral<br>**NLI of LLM summary with original text:** Entailment |
| **English Example 1** | |
| **Text** | By James GallagherHealth editor, BBC News website Under the scheme, 11 Genomics Medicine Centres are being set up in English hospitals to gather DNA samples to help devise targeted treatments for a wide range of diseases. It is focusing on cancer and rare genetic diseases. The aim is to sequence 100,000 genomes within three years in order to develop new tests and drugs. Doctors will offer suitable patients the opportunity to take part in the scheme. They will have to agree to have their genetic code and medical records - stripped of anything that could identify them - made available to drugs companies and researchers. Up to 25,000 cancer patients will have the genetic code of their healthy tissue compared to the genetic code of their tumour. A giant game of spot-the-difference will then take place to identify the precise mutations in DNA that are causing a patient's tumour. This would allow targeted medicines to be developed. Genetic code Previous genetics research has shown how different cancers can be - for example that breast cancer is not one disease but at least 10 - each with a different cause and life expectancy and each needing a different treatment. And the development of targeted drugs such as Herceptin - given only if a patient's breast tumour has a certain mutation - has been possible because of genetics research. Meanwhile, 15,000 patients with rare diseases will have their genome compared with those of their parents and grandparents. Thousands of genetic diseases - which are individually rare but combined affect large numbers of people - could be identified by finding mistakes in the three billion pairs of letters that make up our genetic code. The resulting knowledge could give patients an explanation for a disease that has plagued their entire life. Prof Graeme Black, who will lead the project in Manchester, told the BBC: "It's possible to sequence an individual's entire genetic make-up, their genome, in merely a few days where five years ago that was completely unimaginable. "Therefore, it's possible for conditions where there's a possibility that it's genetic, that we can identify genetic causes much quicker than had been imagined previously." Case study Edward Sherley-Price has first-hand experience of just how little is known about some conditions. His 11-year-old daughter Alysia has regular seizures. She was diagnosed with a developmental delay before her second birthday, but the cause was unknown. It took until 2013 for genetic testing to discover what was wrong - a rare genetic mutation in a gene known as STXBP1. The family say getting a diagnosis has given them a renewed sense of optimism. The 100,000 Genomes Project could help people like Alysia by identifying a specific mutation, which lead to taking part in future drug trials. The NHS said it was aiming to be the most scientifically advanced healthcare system in the world. Target treatment The 11 Genomics Medicines Centres will open across England in February at: The 11 centres are just the first wave of the project, which will eventually cover the whole of England. Scotland, Wales and Northern Ireland are not taking part. The pilots have been under way this year and 3,000 genomes will have been sequenced by January. All the data produced in the 100,000 Genomes project will be stripped of anything that could identify the patient and then be made available to drugs companies and researchers to help them create precision drugs for future generations. The project's leaders say it will be the partnership between the health service, industry and academics that will deliver a new era of genetics-based medicine. 'Devastating diseases' NHS England medical director Prof Bruce Keogh said the impact of genomic medicine will be on the same scale as other British successes including the smallpox vaccine and IVF. He said: "Our NHS is better equipped for the emerging science that will determine the future practice of medicine than any other Western healthcare system. "[It] puts us in a position to unlock a series of secrets about devastating diseases, that have remained hidden for centuries, for the whole of human kind." Life sciences minister George Freeman said: "We want to make the UK the best place in the world to design and discover 21st century medicines." Angela Douglas, chairwoman of the British Society of Genetic Medicine, said: "The challenge of the project will be to embed its outcomes into routine health practice. "The genetics community looks forward to working with researchers, scientists, associated medical specialists and Genomics England to meet that challenge." |
| **Reference Summary** | A new genetics project could help "unlock a series of secrets about devastating diseases", the NHS says. |
| **LLM Summary (Gemma)** | The UK’s National Health Service (NHS) is launching a groundbreaking project to sequence the genomes of 100,000 patients, focusing on cancer and rare genetic diseases, with the goal of developing targeted treatments and becoming a leader in genomic medicine. Eleven Genomics Medicine Centres will collect DNA samples, stripping identifying information before sharing the data with researchers and drug companies. The project aims to identify specific genetic mutations causing diseases – comparing cancerous tissue to healthy tissue and analyzing family genomes – to create precision drugs and offer explanations for previously undiagnosed conditions. Early pilots have already sequenced 3,000 |
| | genomes, and the initiative is expected to unlock secrets about devastating diseases, potentially revolutionizing healthcare and establishing the UK as a hub for 21st-century medicine. While initially focused on England, leaders hope to integrate the findings into routine health practice and foster collaboration between the health service, industry, and academia. |
| **Judge** | **NLI of LLM summary with reference summary**: Neutral<br>**NLI of LLM summary with original text:** Entailment |
| **English Example 2** | |
| **Original Text** | Deputy Al Brouard said a change in the rules would make every day a weekday and stop people having a day of rest. The Commerce and Employment Department plans to launch a consultation this year to see if islanders would support a move to deregulate Sunday trading. Deputy Barry Brehaut said shops should be able to open on a Sunday and a balance could be found. He said: "It would find its own level because people's behaviour is different on a Sunday and people don't want to work every Sunday. If you opened every Sunday, it doesn't mean all the shops would be full." Deputy Brouard said people need a day of rest and the change would not be in everyone's best interests. "It is alright for you to say 'you can go shopping on a Sunday if you want the shops open' but you might be working in income tax office on a Sunday, you might be working in shops yourself. "You make society a different place, you make every day the same, every day becomes a weekday," he said. If the public response supports a change, the law could be updated within 12 months. |
| **Reference Summary** | Relaxing Sunday trading laws will have a "serious impact on society" according to Guernsey's deputy commerce minister. |
| **LLM Summary (Deepseek)** | Deputies in Guernsey are debating whether to deregulate Sunday trading rules. Deputy Al Brouard opposes the change, arguing it would eliminate a day of rest and alter societal rhythm, potentially leading to every day feeling like a weekday. Deputy Barry Brehaut supports allowing shops to open on Sundays, suggesting it could naturally balance as not all shops would necessarily thrive on Sundays. The Commerce and Employment Department plans a consultation this year, with possible law updates within 12 months if supported by the public. |
| **Judge** | **NLI of LLM summary with reference summary**: Neutral<br>**NLI of LLM summary with original text:** Entailment |

*Table 6: Qualitative Error Analysis Examples*

Using our logical LLM (Qwen), we calculated the average confidence scores across all logical classes to obtain the soft logical semantic accuracy for the previously evaluated LLMs on QA, summarization as shown in Tables 7,8, respectively. Notably, all entailment average confidence scores results were approximately %95, demonstrating that most entailment results are correct. The not-entail average confidence scores were between %83 and %90 showing that few samples may have been misclassified by the logical LLM due to AI errors and that could be investigated for complicated samples only using instance-based evaluation. We believe that instance-based evaluation is recommended for practical, real-world deployment of soft logical semantic accuracy. Instance-based evaluation provides a fine-grained diagnosis of error causes, enabling a detailed investigation of error sources. Furthermore, Instance-based evaluation can be used in many use cases, such as validating data augmentation effectiveness and informing sample selection within an active learning framework.

| | LLM | Entail | Not Entail |
| --- | --- | --- | --- |
| **English** | **ALLAM** | 0.95 | 0.87 |
| | **GEMMA** | 0.95 | 0.88 |
| | **LLAVA** | 0.95 | 0.87 |
| | **DeepSeek** | 0.95 | 0.89 |
| | **Command R7B Arabic** | 0.95 | 0.89 |
| **Arabic** | **ALLAM** | 0.95 | 0.85 |
| | **GEMMA** | 0.95 | 0.88 |
| | **LLAVA** | 0.95 | 0.85 |
| | **DeepSeek** | 0.95 | 0.90 |
| | **Command R7B Arabic** | 0.95 | 0.87 |

*Table 7: QA Soft Logical Semantic Metrics*

| Language | LLM | Entail | Not Entail |
|---|---|---|---|
| **English** | **ALLAM** | 0.95 | 0.84 |
| | **GEMMA** | 0.95 | 0.84 |
| | **LLAVA** | 0.95 | 0.83 |
| | **DeepSeek** | 0.95 | 0.83 |
| | **Command R7B Arabic** | 0.95 | 0.84 |
| **Arabic** | **ALLAM** | 0.95 | 0.84 |
| | **GEMMA** | 0.95 | 0.84 |
| | **LLAVA** | 0.95 | 0.83 |
| | **DeepSeek** | 0.95 | 0.84 |
| | **Command R7B Arabic** | 0.95 | 0.84 |

*Table 8: Summarization Soft Logical Semantic Metrics*

## 6. Error Analysis

To evaluate the reliability of E-CONAN Logical LLM, our Qwen-based entailment judge, we compared its predictions with human judgments on a subset of 200 samples for each of the four tasks: English QA, English summarization, Arabic QA, and Arabic summarization, resulting in 800 samples in total.

For both English and Arabic QA, a common source of errors was the verbosity of the evaluated models' responses. In many cases, models explained their selected answers by discussing and comparing multiple candidate options. This additional information sometimes confused the judge, leading it to incorrectly predict non-entailment even when the selected answer was correct. One possible solution is to instruct the evaluated models to provide only the selected answer without further explanation. Alternatively, a predefined template could be used to extract the chosen answer before passing it to the judge.

For summarization tasks for both Arabic and English, the main challenge is that the generated summaries included few additional details not presented in the reference summaries. Human evaluators sometimes disagreed on how to assess these cases. While one evaluator considered the generated summary better as it provided summary with more information, another viewed it as unnecessarily information. This disagreement highlights the difficulty of distinguishing useful additional information from unnecessary details. In its current form, the logical judge provides no mechanism for handling summary length or penalizing unnecessary details.

Overall, these findings suggest that the reliability of entailment-based evaluation depends not only on the correctness of the generated content but also on how responses are structured and how additional information is handled. This highlights the need to consider response verbosity and summary length when designing reliable LLM-based evaluation methods.

## 7. Conclusion

Evaluating Large Language Model (LLM) outputs remains a significant challenge, as traditional lexical metrics (such as BLEU, ROUGE) is limited to lexical and syntax structures and fail to capture diverse linguistic structures, while human evaluation is unscalable and subjective. This challenge increase when using large language models, as we have temperature parameter that tune the level of LLM creativity (we have answer sentences with almost same meaning of reference sentences, but in different words and linguistic structures). Many researchers try to solve this challenge by conducting human evaluations to gain a form of semantic evaluation. Meanwhile, it is time-consuming and not scalable in large datasets. Moreover, human evaluations cannot be used to compare models neither to be used as optimizer indicator in the training phase. Moreover, some recent researches proposed using task-specific semantic metrics like METEOR and CIDEr for translation and image captioning. Thus, we believe that there is a need to have a unified semantic evaluation metric for all NLG tasks. In this paper, we extend our previously proposed methodology of semantic evaluating for generative text tasks. We have evaluated our methodology on two generative tasks: text summarization, and question answering as case studies. Moreover, we evaluated our proposed framework on both English and Arabic dataset as a proof of concept to show that our methodology is language-independent. The main idea of our methodology is inspired by using LLM as a judge, where we propose using Textual Entailment (TE) LLM as an evaluation model. Textual Entailment (TE) is the task that determine if a text has the same meaning as another text or not. Results show a correlation between human evaluation and Semantic Accuracy. As semantic accuracy results are concluded from AI models with error percentage, we proposed a soft semantic accuracy metric based on models’ confidences. In addition, semantic evaluation will enable researchers to evaluate generative models in some tasks on unlabeled datasets. For instance, we only need the resulted text to calculate the semantic accuracy results in summarization, unlike traditional metrics results which need reference text. Although this case study demonstrates the approach in English and Arabic, further validation is required for more languages. This validation is limited to two tasks (QA and summarization) and two languages (English and Arabic). Therefore, future work should broaden the evaluation framework by incorporating a wider array of datasets and NLP tasks, as well as testing a more comprehensive set of Large Language Models across an expanded list of languages.

## Abbreviations

**NLI:** Natural Language Inference
**RTE:** Recognize Textual Entailment

## Funding

No funding.

## Competing Interest

No competing interest.

## Data Availability

All used datasets are available online.